\pdfoutput=1 % Ensure pdflatex compilation on arXiv
\documentclass[letterpaper]{article}
\usepackage{aaai2027}
\nocopyright % Suppress AAAI copyright footer for arXiv preprint; comment out if keeping AAAI-27 copyright notice

\usepackage[hyphens]{url}
\usepackage{graphicx}
\usepackage{natbib}
\usepackage{caption}
\usepackage{amsmath}
\usepackage{amssymb}
\usepackage{bm}
\usepackage{array}
\usepackage{multirow}
\usepackage{booktabs}
\usepackage{algorithm}
\usepackage{algorithmic}
\usepackage{subcaption}
\title{Bridging Local and Global Knowledge Gap: An LLM Augmented Dual-Scale Graph Learning Framework for Joint Information Extraction}
\author{
    Haolong Xiang\textsuperscript{\rm 1,2},
    Jiayi Wan\textsuperscript{\rm 3},
    Xiaolong Xu\textsuperscript{\rm 1}\thanks{Corresponding author.},
    Kun Yi\textsuperscript{\rm 4},
    Lianyong Qi\textsuperscript{\rm 5},
    Fanzhen Liu\textsuperscript{\rm 6},
    Wei Fan\textsuperscript{\rm 7}
}
\affiliations{
    \textsuperscript{\rm 1}School of Computer Science, School of Software, Nanjing University of Information Science and Technology, \\
    Nanjing, P.R. China\\
    \textsuperscript{\rm 2}Key Laboratory of Symbolic Computation and Knowledge Engineering of the Ministry of Education, Jilin University, Changchun, P.R. China\\
    \textsuperscript{\rm 3}School of Basic Medical Sciences, Peking University, Beijing, P.R. China\\
    \textsuperscript{\rm 4}State Information Center, P.R. China\\
    \textsuperscript{\rm 5}College of Computer Science and Technology, China University of Petroleum (East China), Qingdao, P.R. China\\
    \textsuperscript{\rm 6}Division of Science, New York University Abu Dhabi, Abu Dhabi, UAE\\
    \textsuperscript{\rm 7}School of Computer Science, University of Auckland, Auckland, New Zealand\\
    \{hlxiang, xlxu\}@nuist.edu.cn, wanjiayi26@stu.pku.edu.cn, yikun@bit.edu.cn, lianyongqi@upc.edu.cn, \\
    fanzhen.liu@nyu.edu, wei.fan@auckland.ac.nz
}

\begin{document}

\maketitle

\begin{abstract}
Joint Information Extraction (IE) serves as a pivotal step in automated Knowledge Graph construction. Current joint IE methods focus on constructing dependency graphs with identified entities and triggers to capture cross-instance or cross-task dependencies, thereby facilitating accurate extraction of information. However, existing graph-based prediction models employ fully connected graphs to model interactions, neglecting positional awareness and global semantics, which leads to the loss of fine-grained information and inaccurate dependency modeling. To address these limitations, we propose a novel Dual-Scale Graph Learning framework that enhances instance representations at both fine-grained and coarse-grained levels. At the fine-grained level, we introduce Neural Ordinary Differential Equations to model continuous positional dynamics, generating position-sensitive node representations that inject directionality and distance-awareness into the graph structure. Concurrently, an adaptive distance decay mechanism is designed to dynamically adjust connection strengths between nodes based on relation types, enabling precise modeling of spatial dependencies at various scales. At the coarse-grained level, we construct a global information prompt library using a Large Language Model (LLM) and employ a density-adaptive fusion strategy to dynamically balance local positional information with global semantic knowledge. Extensive experiments on four benchmark datasets demonstrate that our proposed framework outperforms state-of-the-art baselines, validating the effectiveness of our framework.
\end{abstract}

\section{Introduction}
Information Extraction (IE) serves as the fundamental engine for transforming unstructured text into structured data, acting as a cornerstone for automated Knowledge Graph (KG) construction~\cite{zhang-soh-2024-extract} and supporting downstream applications such as aspect-based sentiment analysis~\cite{wu-etal-2025-absa} and company risk monitoring from financial news~\cite{pei-etal-2024-modeling}. For instance, extracting event triggers and argument relations enables the automatic construction of event timelines for decision analysis; identifying protein interactions accelerates biomedical discovery. Traditional IE methods often employ isolated, task-specific classifiers in a pipeline manner to handle Named Entity Recognition (NER), Relation Extraction (RE), and Event Extraction (EE) separately~\cite{li2024knowcoder,li2022midtd}. However, this pipeline approach ignores inherent cross-task dependencies and suffers from error propagation~\cite{cheng2025joint}.

\begin{figure}[t]
    \centering
    \includegraphics[width=0.95\linewidth]{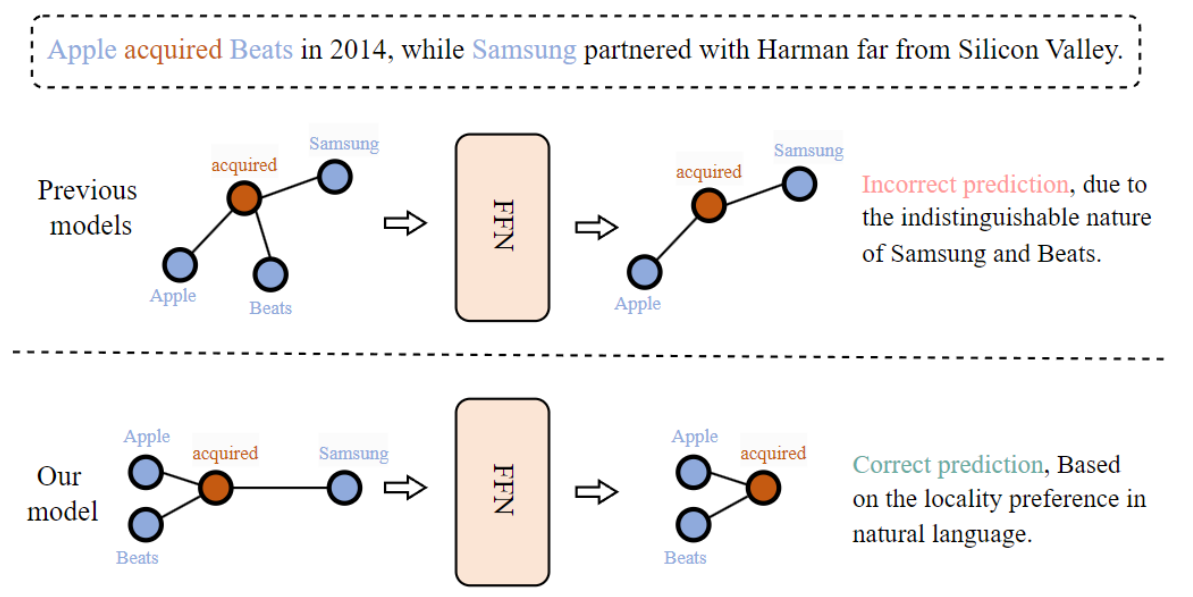}
    \caption{Limitations of uniform fully-connected graphs vs. our distance-aware graph modeling.}
    \vspace{-0.6cm}
    \label{fig:graph_limitations}
\end{figure}

To fully leverage cross-task and cross-instance dependencies, joint information extraction models have been proposed~\cite{zaratiana2024autoregressive}. Existing joint IE methods typically model the task as a graph prediction problem, capturing all possible instance-pair interactions through fully connected graphs~\cite{wang-etal-2024-true}. To exploit dependencies in instance representations, neural networks that automatically learn dependencies have been developed for joint IE representation learning, thereby improving generalization performance across various IE tasks~\cite{van2021cross}. Recently, CRFIE~\cite{CRFIE} models joint information extraction as high-order conditional random fields with binary and ternary factors to effectively capture cross-task interactions. These methods naturally model IE tasks as graph prediction problems using fully connected graphs for all instance-pair interactions. Current fully connected architectures connect all instance pairs equally without directionality or distance awareness, failing to model such spatial-semantic dependencies~\cite{luo-etal-2024-synergetic}. Additionally, averaging word vectors within spans yields coarse-grained representations, preventing models from distinguishing subtle semantic differences across contexts. This causes models to learn dependency probability distributions from training data rather than relying on input text~\cite{zhang2025survey}.

Existing graph-based joint IE approaches have clear drawbacks despite competitive performance~\cite{jin2022graphhinge}, as fully connected graphs uniformly connect all candidate pairs and ignore the inherent linear locality of natural language where entity-event semantic relevance depends heavily on relative token positions~\cite{roy2024graph}. As illustrated in Fig.~\ref{fig:graph_limitations}, such uniform pairing triggers wrong predictions for identical-type entities in separate contexts such as organizational mentions of ``Apple'' and ``Samsung'' or corporate references to ``Beats'' and ``Harman'' since positional and distance signals are discarded, and average pooling over span tokens further eliminates subtle fine-grained semantics that differentiate the same entity across varied text contexts. Pure local features also fail to capture intricate cross-task and cross-instance dependencies widespread in entity-sparse texts with diverse relations and events. Standard pre-trained encoders only deliver generic context without task-specific global semantic priors, leading to flawed reasoning for multi-entity event chains requiring commonsense or domain knowledge~\cite{zhong2020frustratingly,zhu2024multi}. This creates a core challenge to design architectures balancing local perception and targeted global modeling instead of simply enlarging training datasets.

To alleviate these limitations, this paper proposes an LLM-Augmented Dual-Scale Graph Learning framework named BLG that enhances instance representations at both fine-grained and coarse-grained levels, injecting position-aware capabilities and global semantic information into traditional fully connected graph structures. Finally, extensive experiments on four benchmark datasets demonstrate the superiority of our proposed framework against all SOTA baselines.

Our contributions are summarized as follows:
\begin{itemize}
    \item By unifying local and global knowledge representations, our model delivers fuller textual semantics via integrated fine-grained positional modeling and coarse-grained semantic augmentation.

    \item At the local scale, we adopt continuous position dynamics for position-aware node encoding and introduce a distance decay mechanism to link spatial proximity to semantic relevance, remedying the directional and spatial limitations of conventional fully connected graphs.

    \item At the global scale, we propose a Density-Adaptive Fusion Strategy to dynamically tune weights for local structural features and global LLM priors, enabling the model to exploit external knowledge for sparse text and rely on accurate local signals for dense input.

    \item Multi-group experiments including main prediction comparisons and ablation studies on four benchmark datasets demonstrate that our proposed framework achieves superior state-of-the-art performance.
\end{itemize}

\section{Related Work}
\label{related}
This section systematically reviews the development of related work from two dimensions: the evolution of joint IE frameworks and the advancement in instance interaction modeling~\cite{lu2021text2event,hu2024give,dai2024deepseekmoe}.

\paragraph{Joint Information Extraction.}
Early joint IE works adopt multi-task parameter sharing with shared BiLSTM/BERT encoders~\cite{luan2019general} to capture implicit cross-task correlations, achieving implicit low-level feature sharing. Classic methods include DYGIE++~\cite{wadden2019entity}, which models inter-instance interactions via dynamic span graph propagation, and OneIE~\cite{ONEIE}, which optimizes predictions with global features and type constraints. However, these approaches only learn implicit dependencies without explicit structural modeling.
Recent graph-based methods explicitly model instance interactions, e.g., FourIE~\cite{van2021cross} adds graph regularization for consistent prediction, and GraphIE~\cite{van2022joint} optimizes dependency graphs via contrastive estimation. Then, CRFIE~\cite{CRFIE} formalizes Joint IE as a high-order conditional random field, capturing complex interaction patterns through binary and ternary factors. Even so, fully connected graphs introduce structural noise and cannot handle sparse open-world text well.

\paragraph{Instance Interaction and Dependency Modeling.}
Early methods rely on parameter sharing to realize multi-task synergy. AMRIE~\cite{zhang2021abstract} improves representations by introducing AMR semantic graph priors. Position-aware works include Neural ODE Transformers~\cite{tong2025neural}, which parameterize Transformer layers as continuous dynamics, and vision model DUET~\cite{chen2022think} with dual-scale encoding. These positional designs inspire our work but lack multi-scale distance decay to differentiate semantic dependencies. With the advent of Large Language Models (LLMs), Ko et al.~\cite{ko2024hierarchical} employ a hierarchical graph framework to analyze LLM knowledge utilization, revealing the complementarity between local and global information. TTM-RE~\cite{gao2024ttm} further improves relation extraction through memory-augmented semantic modeling. Unfortunately, most integrate external knowledge via static fusion strategies with fixed weights for all inputs, ignoring heterogeneous information density~\cite{nasibullah2024navigating}. Entity-sparse texts need global semantics to capture implicit relations, while entity-dense texts are disrupted by redundant global priors and rely on local structures.

Current graph IE methods fail to capture directional spatial-semantic correlations and integrate global commonsense cues for dependency reasoning. We fill this gap with a dual-scale graph framework that unifies fine positional modeling and sparsity-aware global semantic information.

\begin{figure*}[t]
    \centering
    \includegraphics[width=0.92\linewidth]{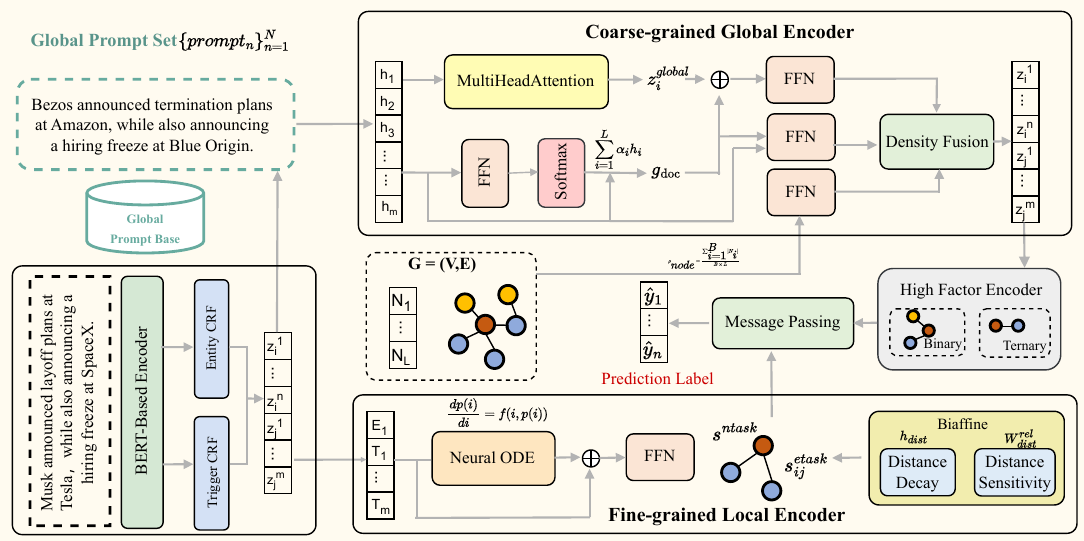}
    \caption{Overview of the proposed BLG framework with four core components: candidate span identification, dual-scale graph encoding, high-order factor encoding, and joint decoding.}
    \vspace{-0.4cm}
    \label{fig:overview}
\end{figure*}

\section{Problem Statement}
\label{problem}
In this paper, IE is formulated as a graph prediction task. This unified framework simultaneously addresses three core IE tasks: Named Entity Recognition, Relation Extraction, and Event Extraction. We perform entity, relation, and event extraction within a unified model. Specifically, given an input sentence, we formalize it as a graph $G = (V,E)$ prediction task, where $V$ denotes the node set and $E$ denotes the directed edge set. Each node $v = (a,b,l) \in V$ represents an entity mention or event trigger, where $a$ and $b$ denote the start and end of the span, and $l \in L^{entity}$ or $l \in L^{event}$ is the label of this span. The representation of each edge $e_{ij} = (i,j,r) \in E$ is similarly defined, representing the label of the relationship from node $i$ to node $j$.

\section{Methodology}
\label{Methodology}
In this section, we present the overall architecture of BLG, including candidate detection, dual-scale graph encoding, high-order factor modeling and joint decoding. As shown in Fig.~\ref{fig:overview}, it first extracts entity and trigger nodes, then refines representations via two encoders. The local encoder captures positional patterns and relation-aware distance biases, while the global encoder integrates LLM prompts through density-adaptive fusion conditioned on instance sparsity. Combined dual-scale embeddings produce node, binary and ternary factor scores, followed by mean-field variational inference for joint extraction.

\subsection{Identification Module}

The identification module extracts candidate entity spans and event triggers that form the nodes of the subsequent graph. Given an input sentence $\mathbf{w}=(w_1,w_2,\ldots,w_n)$, we first obtain contextualized token representations using a pretrained BERT encoder:
\begin{align}
    \mathbf{H}
    =
    [\mathbf{h}_1,\mathbf{h}_2,\ldots,\mathbf{h}_n]
    =
    \operatorname{BERT}(\mathbf{w}),
    \label{eq:bert_encoding}
\end{align}
where $\mathbf{h}_k\in\mathbb{R}^{d}$ denotes the $d$-dimensional contextual representation of the $k$-th token.

Enumerating all spans brings heavy computation and irrelevant fragments. Following~\cite{zhang2021abstract}, we use two separate linear-chain CRFs to extract entities and triggers from BERT embeddings, with span representations averaged across inner tokens. This pre-trained CRF module remains frozen during subsequent graph modeling.

For a candidate node $i$ covering the token interval $[a_i,b_i]$, its initial span representation is computed as:
\begin{align}
    \mathbf{z}_i^{\mathrm{span}}
    =
    \frac{1}{b_i-a_i+1}
    \sum_{k=a_i}^{b_i}
    \mathbf{h}_k.
    \label{eq:span_representation}
\end{align}

\subsection{Dual-scale Graph Encoding Module}

The identified entity spans and event triggers are organized into a fully connected candidate graph $G=(V,E)$, where $V$ and $E$ represent candidate nodes and potential relational/argument edges. Contextual span representations carry sentence-wide semantics yet fail to encode pairwise directional and distance cues, motivating our dual-scale encoding to capture local position-aware features and global supplementary semantics.

\textbf{Fine-grained Local Encoding.}
The local encoder first injects continuous positional information into each candidate representation. Rather than assigning an independent discrete embedding to every position, we formulate the position state as a continuous dynamical system~\cite{liu2020learning}:
\begin{align}
    \frac{d\mathbf{p}(\tau)}{d\tau}
    =
    f_{\theta}\bigl(\tau,\mathbf{p}(\tau)\bigr),
    \label{eq:ode_dynamics}
\end{align}
where $\mathbf{p}(\tau)$ denotes the position state at continuous position $\tau$, and $f_{\theta}$ is a neural dynamics function. We parameterize the dynamics using a two-layer feed-forward network:
\begin{align}
    f_{\theta}\bigl(\tau,\mathbf{p}(\tau)\bigr)
    =
    \mathbf{W}_{2}
    \sigma\!\left(
    \mathbf{W}_{1}
    [\mathbf{p}(\tau);\tau]
    +
    \mathbf{b}_{1}
    \right)
    +
    \mathbf{b}_{2}.
    \label{eq:ode_function}
\end{align}

For node $i$, let $c_i=(a_i+b_i)/2$ denote the center of its span. Its continuous position representation is obtained by integrating the dynamics from the initial state $\mathbf{p}(0)$ to $c_i$:
\begin{align}
    \mathbf{p}(c_i)
    =
    \mathbf{p}(0)
    +
    \int_{0}^{c_i}
    f_{\theta}\bigl(\tau,\mathbf{p}(\tau)\bigr)
    \,d\tau.
    \label{eq:ode_integration}
\end{align}

The resulting position state is incorporated into the span representation through a gated residual connection:
\begin{align}
    \mathbf{z}_i^{\mathrm{local}}
    =
    \mathbf{z}_i^{\mathrm{span}}
    +
    \lambda_p
    \cdot
    \operatorname{Dropout}
    \bigl(\mathbf{p}(c_i)\bigr),
\label{eq:local_representation}
\end{align}
where $\lambda_p=\sigma(g_p)$ controls the contribution of positional information, $g_p$ denotes a learnable scalar. We initialize $g_p$ with a small value so that the model begins close to the original span representation and gradually learns to incorporate position-aware features.

The local node representation is passed through task-specific classifiers to obtain entity and event-type scores:
\begin{align}
    \mathbf{s}_{i}^{\,n}
    =
    \operatorname{FFN}^{n}
    \left(
    \mathbf{z}_i^{\mathrm{local}}
    \right),
    \qquad
    n\in\{\mathrm{entity},\mathrm{event}\}.
    \label{eq:node_score}
\end{align}

For a potential edge from node $i$ to node $j$, separate feed-forward networks model the source and target roles of the two nodes. Their element-wise interaction is projected into the relation or argument label space:
\begin{align}
    \mathbf{e}_{ij}^{\,e}
    =
    \left(
    \operatorname{FFN}^{e\text{-}s}
    (\mathbf{z}_i^{\mathrm{local}})
    \circ
    \operatorname{FFN}^{e\text{-}t}
    (\mathbf{z}_j^{\mathrm{local}})
    \right)
    \mathbf{H}^{e},
    \label{eq:edge_score}
\end{align}
where $e\in\{\mathrm{relation},\mathrm{argument}\}$, $\mathbf{H}^{e}$ maps the interaction representation into the corresponding label space, and $\circ$ denotes element-wise multiplication.

Treating all candidate pairs uniformly may introduce noisy long-range interactions. We therefore introduce a relation- and role-specific distance modeling mechanism. The token distance between two nodes and its normalized value are defined as:
\begin{align}
    d_{ij}
    =
    |c_i-c_j|,
    \qquad
    \hat{d}_{ij}
    =
    \frac{d_{ij}}{d_{\max}},
    \label{eq:node_distance}
\end{align}
where $d_{\max}$ denotes the maximum valid distance in the input sequence.

We encode the normalized distance at multiple frequency scales using sinusoidal functions:
\begin{align}
    \mathbf{h}_{\mathrm{dist}}(d_{ij})
    =
    \bigoplus_{k=0}^{K-1}
    \left[
    \sin\!\left(
    \frac{\hat{d}_{ij}}
    {\gamma^{2k/K}}
    \right);
    \cos\!\left(
    \frac{\hat{d}_{ij}}
    {\gamma^{2k/K}}
    \right)
    \right],
    \label{eq:distance_encoding}
\end{align}
where $\gamma$ is a scaling factor, $K$ denotes the number of frequency bands, and $\bigoplus$ denotes vector concatenation.

For each relation or argument label $r$, the distance-aware edge score is computed as:
\begin{align}
    s_{ij,r}^{\,e}
    =
    e_{ij,r}^{\,e}
    +
    \left(
    \mathbf{w}_{r}^{\mathrm{dist}}
    \right)^{\top}
    \mathbf{h}_{\mathrm{dist}}(d_{ij}),
    \label{eq:distance_aware_score}
\end{align}
where the type-specific distance preference vector is generated from the corresponding label embedding:
\begin{align}
    \mathbf{w}_{r}^{\mathrm{dist}}
    =
    \operatorname{FFN}_{\mathrm{dist}}
    \left(
    \mathbf{e}_{r}^{\mathrm{type}}
    \right).
    \label{eq:distance_preference}
\end{align}

\begin{figure}[t]
    \centering
    \includegraphics[width=0.9\linewidth]{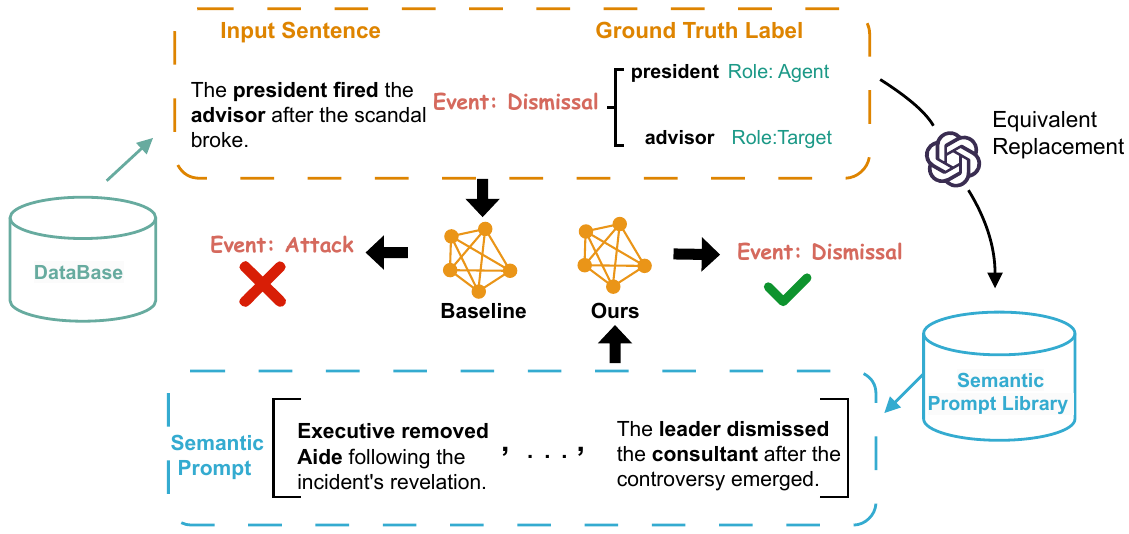}
    \caption{Prediction comparison between BLG and the baseline. BLG correctly classifies ``fired'' as a Dismissal event rather than an Attack event.}
    \vspace{-0.4cm}
    \label{fig:argument_database}
\end{figure}

\textbf{Coarse-grained Global Encoding.}
Local graph representations lack sufficient cues for entity- and trigger-sparse text. As shown in Fig.~\ref{fig:argument_database}, our LLM-built semantic prompt library supplies supplementary context, enabling BLG to correctly identify the Dismissal event of ``fired'' instead of misclassifying it as Attack. To incorporate such global semantics, we pre-construct a prompt library: for each sentence, the LLM generates semantically equivalent variants via fixed prompts and synonym replacement, which are cached before training.

Given an input sentence $\mathbf{w}$ and its retrieved semantic prompt $\hat{\mathbf{w}}$, we encode their concatenation using BERT:
$\mathbf{H}^{g}
    =
    \operatorname{BERT}
    ([\mathbf{w};\hat{\mathbf{w}}])
    =
    [\mathbf{h}^{g}_{1},\ldots,\mathbf{h}^{g}_{L_g}].$ A document-level semantic representation is then computed through attention-weighted pooling:
\begin{align}
    \eta_k
    =
    \operatorname{softmax}_{k}
    \left(
    \mathbf{v}_{\mathrm{doc}}^{\top}
    \mathbf{h}^{g}_{k}
    +
    b_{\mathrm{doc}}
    \right),
    \mathbf{g}_{\mathrm{doc}}
    =
    \sum_{k=1}^{L_g}
    \eta_k
    \mathbf{h}^{g}_{k}.
\label{eq:document_representation}
\end{align}

Attention weights highlight tokens carrying key global semantics from the input and retrieved prompt. We take local node representations as queries and global encoded sequences as keys and values to compute globally aware node embeddings:
\begin{align}
    \mathbf{z}_i^{\mathrm{global}}
    =
    \operatorname{MultiHeadAttn}
    \left(
    \mathbf{z}_i^{\mathrm{local}},
    \mathbf{H}^{g},
    \mathbf{H}^{g}
    \right).
    \label{eq:global_representation}
\end{align}
Global semantic signals contribute unevenly across inputs: sparse sentences have limited nodes and local interactions, while dense texts carry abundant structural clues. We define instance sparsity for a sentence with candidate node set \(\mathcal{N}\) and $L$ tokens as:
\begin{align}
    \rho
    =
    1-
    \frac{|\mathcal{N}|}{L}.
    \label{eq:instance_sparsity}
\end{align}
A larger $\rho$ indicates a sparser input, where global semantic priors are expected to be more useful. The sparsity score is transformed into an adaptive global weight:
\begin{align}
    w^{\mathrm{global}}
    =
    \sigma
    \left(
    \operatorname{FFN}_{\mathrm{sparsity}}
    (\rho)
    \right).
    \label{eq:global_weight}
\end{align}

Finally, the local representation, globally aware representation, and document-level context are integrated through the proposed density-adaptive fusion mechanism:
\begin{align}
    \mathbf{z}_{i}^{\mathrm{fused}}
    &=
    \boldsymbol{\alpha}_{i}
    \circ
    \mathbf{z}_{i}^{\mathrm{local}}
    +
    w^{\mathrm{global}}
    \boldsymbol{\beta}_{i}
    \circ
    \mathbf{z}_{i}^{\mathrm{global}}
    +
    \mathbf{w}_{c}
    \circ
    \mathbf{g}_{\mathrm{doc}},
\label{eq:density_fusion}
\end{align}
where $\mathbf{w}_{c}$ represents a trainable context gate. The sparsity-dependent weight explicitly modulates the contribution of the global branch, while $\boldsymbol{\alpha}_{i}=
    \sigma
    \left(
    \mathbf{W}_{\alpha}
    [\mathbf{z}_{i}^{\mathrm{local}};
    \mathbf{g}_{\mathrm{doc}}]
    +
    \mathbf{b}_{\alpha}
    \right)$ and $\boldsymbol{\beta}_{i}=
    \sigma
    \left(
    \mathbf{W}_{\beta}
    [\mathbf{z}_{i}^{\mathrm{global}};
    \mathbf{g}_{\mathrm{doc}}]
    +
    \mathbf{b}_{\beta}
    \right)$ determine the feature-wise relevance of the local and global representations.

\subsection{High-Order Factor Encoding}
Unary potentials for joint prediction come from node scores in Eq.~\eqref{eq:node_score} and distance-aware edge scores in Eq.~\eqref{eq:distance_aware_score}. We introduce binary and ternary high-order factors to capture structured extraction dependencies. Binary factors constrain paired edges sharing one node and ternary factors enforce label consistency between edges and their two endpoints. All high-order potentials are derived from dual-scale fused representations, enabling joint inference with both fine positional signals and global semantic cues.

For a binary factor involving two edges $(i,j)$ and $(i,k)$ that share node $i$, the fused node representations are projected into joint and individual factor spaces:
\begin{align}
    \mathbf{g}_{i}^{\mathrm{joint}}
    &=
    \operatorname{FFN}^{\mathrm{joint}}
    \left(
    \mathbf{z}_{i}^{\mathrm{fused}}
    \right),
    \qquad
    \mathbf{g}_{i}^{\mathrm{sole}}
    =
    \operatorname{FFN}^{\mathrm{sole}}
    \left(
    \mathbf{z}_{i}^{\mathrm{fused}}
    \right).
    \label{eq:binary_projection}
\end{align}

Let $r_m$ and $r_n$ denote the labels of the two edges, with corresponding label embeddings $\mathbf{h}_{m}^{1}$ and $\mathbf{h}_{n}^{2}$. Their binary correlation score is computed as:
\begin{align}
    s_{ijkmn}^{\mathrm{bin}}
    =
    \sum_{a=1}^{d_3}
    \left(
    \mathbf{g}_{i}^{\mathrm{joint}}
    \circ
    \mathbf{g}_{j}^{\mathrm{sole}}
    \circ
    \mathbf{g}_{k}^{\mathrm{sole}}
    \circ
    \mathbf{h}_{m}^{1}
    \circ
    \mathbf{h}_{n}^{2}
    \right)_{a}.
    \label{eq:binary_score}
\end{align}
The binary factor propagates evidence between predictions that share a common entity or event-trigger node, thereby improving cross-instance consistency.

For a ternary factor involving an edge $(i,j)$ and its two endpoint nodes, the fused representations of the endpoints are projected into source and target factor spaces:
\begin{align}
    \mathbf{g}_{i}^{\mathrm{ter\text{-}s}}
    &=
    \operatorname{FFN}^{\mathrm{ter\text{-}s}}
    \left(
    \mathbf{z}_{i}^{\mathrm{fused}}
    \right),
    \qquad
    \mathbf{g}_{j}^{\mathrm{ter\text{-}t}}
    =
    \operatorname{FFN}^{\mathrm{ter\text{-}t}}
    \left(
    \mathbf{z}_{j}^{\mathrm{fused}}
    \right).
    \label{eq:ternary_projection}
\end{align}

Let $l_p$ and $l_q$ denote the candidate labels of the source and target nodes, respectively, and let $r_m$ denote the candidate edge label. The ternary correlation score is defined as:
\begin{align}
    s_{ijpqm}^{\mathrm{ter}}
    =
    \sum_{a=1}^{d_4}
    \left(
    \mathbf{g}_{i}^{\mathrm{ter\text{-}s}}
    \circ
    \mathbf{g}_{j}^{\mathrm{ter\text{-}t}}
    \circ
    \mathbf{e}_{p}^{\mathrm{head}}
    \circ
    \mathbf{e}_{q}^{\mathrm{tail}}
    \circ
    \mathbf{h}_{m}^{\mathrm{edge}}
    \right)_{a}.
    \label{eq:ternary_score}
\end{align}
The ternary factor encourages consistency between an edge prediction and the semantic labels of its endpoint nodes, thereby modeling cross-task dependencies. Detailed label-space definitions, factor dimensions, and the symmetry property of the binary factor are provided in Appendix~\ref{sec:appendix_inference}.

\subsection{Decoding Module}

We adopt mean-field variational inference (MFVI) for intractable high-order graph joint decoding, updating node and edge posteriors via asynchronous message passing. Let $X$ denote the complete set of node and edge variables. Their joint distribution is defined as:
\begin{align}
    P(X\mid\mathbf{w})
    \propto
    \exp
    \left(
    \sum_{i}
    s_{i}^{\,n}
    +
    \sum_{i,j}
    s_{ij}^{\,e}
    +
    \sum_{c}
    s_{c}^{\mathrm{bin}}
    +
    \sum_{c'}
    s_{c'}^{\mathrm{ter}}
    \right).
    \label{eq:joint_distribution}
\end{align}

Exact inference in this high-order graphical model is intractable. MFVI therefore approximates the joint posterior through iterative message passing. For an edge variable $X_{ij}$ with candidate label $r_m$, the binary and ternary messages at iteration $t$ are computed as:
\begin{align}
\begin{split}
    F_{\mathrm{bin}}^{(t)}
    (X_{ij}=r_m)
    &=
    \sum_{k}
    \sum_{r_n}
    \alpha_{\mathrm{bin}}\,
    s_{ijkmn}^{\mathrm{bin}}\,
    Q_{ik}^{(t)}(r_n),\\
    F_{\mathrm{ter}}^{(t)}
    (X_{ij}=r_m)
    &=
    \sum_{l_p}
    \sum_{l_q}
    s_{ijpqm}^{\mathrm{ter}}\,
    Q_i^{(t)}(l_p)\,
    Q_j^{(t)}(l_q).
\end{split}
\label{eq:factor_messages}
\end{align}
The binary message aggregates evidence from neighboring edges that share a node, while the ternary message aggregates evidence from the current label distributions of the two endpoint nodes.

The posterior distribution of edge $X_{ij}$ is updated by combining its distance-aware unary score with the two high-order messages:
\begin{align}
\begin{split}
    Q_{ij}^{(t+1)}(r_m)
    &=
    \operatorname{softmax}_{r_m}
    \Bigl(
    s_{ij,m}^{\,e}
    +
    \beta_{1}
    F_{\mathrm{bin}}^{(t)}
    (X_{ij}=r_m)\\
    &\qquad\qquad
    +
    \beta_{2}
    F_{\mathrm{ter}}^{(t)}
    (X_{ij}=r_m)
    \Bigr).
\end{split}
\label{eq:edge_posterior}
\end{align}

Node posteriors are updated by aggregating messages from linked high-order factors. Iterative message passing jointly refines entity, trigger, relation and argument predictions instead of separate decoding. We select the maximum-posterior label for all nodes and edges after convergence. Full initialization, node update formulas and asynchronous MFVI steps are given in Appendix~\ref{sec:appendix_inference}.

\subsection{Multi-task Learning}

BLG jointly optimizes entity recognition, relation extraction, event-trigger classification, and event-argument classification. For task $t$, the cross-entropy objective and the overall multi-task loss are:
\begin{align}
\mathcal{L}=
    \sum_{t\in\mathcal{T}}
    \mathcal{L}_{t}
    =\sum_{t\in\mathcal{T}}
    -\frac{1}{N_t}
    \sum_{i=1}^{N_t}
    \left(
    \mathbf{y}_{i}^{t}
    \right)^{\top}
    \log
    \hat{\mathbf{p}}_{i}^{t},
\label{eq:multitask_loss}
\end{align}
where $\mathcal{T}$ denotes the set of extraction tasks, $N_t$ is the number of training instances for task $t$, $\mathbf{y}_{i}^{t}$ is the gold one-hot label, and $\hat{\mathbf{p}}_{i}^{t}$ is the predicted posterior distribution obtained through joint inference.

Directly summing task losses may produce conflicting gradients. Following PCGrad~\cite{yu2020gradient}, two task gradients $\mathbf{g}_{t}$ and $\mathbf{g}_{t'}$ are considered conflicting when $\mathbf{g}_{t}^{\top}\mathbf{g}_{t'}<0$. In this case, $\mathbf{g}_{t}$ is projected onto the normal plane of $\mathbf{g}_{t'}$:
\begin{align}
    \mathbf{g}_{t}
    \leftarrow
    \mathbf{g}_{t}
    -
    \frac{
    \mathbf{g}_{t}^{\top}
    \mathbf{g}_{t'}
    }{
    \|\mathbf{g}_{t'}\|_{2}^{2}
    }
    \mathbf{g}_{t'}.
    \label{eq:pcgrad}
\end{align}

The projection is applied across conflicting task pairs before the final parameter update. The overall BLG procedure is summarized in Appendix~\ref{sec:Algorithm}.

\section{Experiments}
\label{Experiments}
\subsection{Experimental Setup}
\paragraph{Datasets.}
This study evaluates the proposed joint IE model on four widely used datasets, following the precedent set by prior work in this domain \cite{lu2022unified,recollect}. The datasets used in our experiments are: ACE05-R, ACE05-E, ACE05-E+, and ERE-EN. Detailed dataset descriptions are provided in Appendix~\ref{sec:appendix_datasets}.

\paragraph{Metrics.}
Following established dataset-specific evaluation protocols, we report F1 scores using the conventional metric set for each benchmark to ensure direct comparability with prior work~\cite{ONEIE,wang2021unire,CRFIE}. The dataset-specific combinations of these metrics are detailed in Appendix~\ref{sec:appendix_datasets}.

\paragraph{Baselines.} To thoroughly assess the effectiveness of our proposed model for joint IE, we compare it against state-of-the-art generative and classification models. Please refer to the Appendix \ref{sec:appendix_baselines} for more details.

\paragraph{Implementation Details.}
All experiments were implemented using the PyTorch deep learning framework. Text inputs were processed using WordPiece tokenization with special tokens [CLS] and [SEP] added. The implementation details of each module can be found in Appendix \ref{sec:appendix_implementation}.

\begin{table}[t]
\centering
\small
\setlength{\tabcolsep}{1.8pt}
\renewcommand{\arraystretch}{1.02}
\caption{Average F1 scores on ACE05-E+. UIE uses T5-large; PURE and UniRE use ALBERT-XXLarge-v1; all other models use BERT-large.}
\label{ace05-e}

\resizebox{\columnwidth}{!}{%
\begin{tabular}{@{}lcccccc@{}}
\hline
\multirow{2}{*}{Models}
& \multicolumn{6}{c}{ACE05-E+} \\
\cline{2-7}
& Ent & Rel & Tri-I & Tri-C & Arg-I & Arg-C \\
\hline
DYGIE++~\cite{wadden2019entity}
& 89.9 & 58.1 & -- & -- & -- & -- \\

OneIE~\cite{ONEIE}
& 89.6 & 58.6 & 75.6 & 72.8 & 57.3 & 54.8 \\

PURE~\cite{zhong2020frustratingly}
& -- & -- & -- & 71.8 & -- & 54.4 \\

UniRE~\cite{wang2021unire}
& 90.4 & 66.0 & 76.3 & 74.6 & \underline{61.7} & 58.2 \\

GraphIE~\cite{van2022joint}
& 91.1 & 65.4 & 76.9 & 74.8 & \textbf{62.5} & 59.9 \\

UIE~\cite{lu2022unified}
& -- & -- & -- & 73.4 & -- & 54.8 \\

CRFIE~\cite{CRFIE}
& 90.9 & 65.8 & \underline{77.4} & \underline{75.5} & 60.8 & 58.8 \\

HPRN~\cite{zhong2026hierarchical}
& \underline{91.6} & \underline{66.2} & -- & 75.1 & -- & \textbf{60.2} \\
\hline
\textbf{BLG}
& \textbf{92.1}
& \textbf{68.1}
& \textbf{77.8}
& \textbf{75.7}
& \textbf{62.5}
& \underline{60.1} \\
\hline
\end{tabular}%
}
\end{table}

\subsection{Main Results}

\begin{table}[t]
\scriptsize
\caption{Average F1 scores on ACE05-R. The UIE, DYGIE++ (OneIE), ATG, and other model results are obtained using T5-large, BERT-large, DeBERTa, and ALBERT-XXLarge-v1 pre-trained models, respectively.}
\label{ace05-r}
\centering
\resizebox{\columnwidth}{!}{
\begin{tabular}{lccc}
\hline
\multirow{2}{*}{Models}                                                   & \multicolumn{3}{c}{ACE05-R}                   \\ \cline{2-4}
                                                                          & Ent           & Rel           & Rel+          \\ \hline
DYGIE++ \cite{wadden2019entity}      & 88.6          & 63.4          & -             \\
OneIE \cite{ONEIE}                     & 88.8          & 67.5          & -             \\
PURE \cite{zhong2020frustratingly} & 89.7          & 69.0          & 65.6          \\
UniRE \cite{wang2021unire}             & 90.2       & -             & 66.0          \\
GraphIE   \cite{van2022joint}        & 88.9          & 68.5          & -             \\
UIE    \cite{lu2022unified}              & 86.3          & 68.2          & 66.1          \\
CRFIE  \cite{CRFIE}                     & 90.1          & \underline{70.4}          & \underline{68.3}          \\
Recollect  \cite{recollect}                     & \underline{90.3}         & 69.7        & 67.7          \\ 
ATG  \cite{zaratiana2024autoregressive}                      & 90.1          & 68.7         & 66.2         \\ 
 \hline
\textbf{BLG}                                                                      & \textbf{91.2} & \textbf{71.1} & \textbf{69.6} \\ \hline
\end{tabular}
}
\end{table}

\paragraph{Results Analysis on ACE05-E+.}
Table~\ref{ace05-e} reports the results on ACE05-E+, which provides a comprehensive joint IE setting by jointly evaluating entity recognition, relation extraction, event-trigger extraction, and event-argument extraction. BLG achieves F1 scores of 92.1\%, 68.1\%, 77.8\%, 75.7\%, 62.5\%, and 60.1\% on Ent, Rel, Tri-I, Tri-C, Arg-I, and Arg-C, respectively. Compared with CRFIE, BLG improves these six metrics by 1.2, 2.3, 0.4, 0.2, 1.7, and 1.3 percentage points, respectively.

Among the compared systems, BLG achieves the best results on Ent, Rel, Tri-I, and Tri-C, ties GraphIE for the best Arg-I score, and ranks second on Arg-C, only 0.1\% below HPRN. The larger improvements on relation and argument extraction suggest that our proposed framework is particularly beneficial for edge-level predictions, which depend on both local structural cues and sentence-level context. The complete ACE05-E results are reported in Appendix~\ref{sec:More Experimental Results}, where BLG achieves the best entity-recognition result and the second-best results on all reported event-extraction metrics.

\paragraph{Results Analysis on ACE05-R.} Table~\ref{ace05-r} reports results on the relation-centric ACE05-R dataset, where BLG achieves SOTA across all metrics with 91.2\% entity F1, 71.1\% standard relation F1 and 69.6\% strict Rel+ F1, consistently outperforming CRFIE by notable margins and validating our dual-scale graph encoder's ability to jointly model local entities and cross-span relational dependencies. When shifting to the stricter Rel+ metric requiring accurate entity boundary and relation type prediction, BLG only suffers a 1.5-point F1 drop, far smaller than CRFIE's 2.1-point and PURE's 3.4-point declines. This stable performance stems from our joint design. The fine-grained branch retains entity positional information and captures relation-specific spatial patterns via adaptive distance modeling, while the coarse-grained branch supplements missing global semantics from LLM prompts, together balancing local structural signals and global knowledge for robust relation extraction.

\begin{table}[t]
\caption{Average F1 on ERE-EN. All model results are obtained using the bert-large pre-trained model, except for AMRIE, which utilizes roberta-large.}
\label{ere-en}
\centering
\resizebox{\columnwidth}{!}{
\begin{tabular}{lcccccc}
\hline
\multirow{2}{*}{Models}                                            & \multicolumn{6}{c}{ERE-EN}                                                                    \\ \cline{2-7}
                                                                   & Ent           & Rel           & Tri-I         & Tri-C         & Arg-I         & Arg-C         \\ \hline
OneIE~\cite{ONEIE}   \qquad \qquad               & 86.3          & 52.8          & 66.0          & 57.3          & 43.7          & 42.1          \\
AMRIE~\cite{zhang2021abstract}  & 87.1          & 55.1        & 67.8          & 60.0          & 48.9          & 45.0          \\
CRFIE~\cite{CRFIE}                & 86.7          & 54.7          & \underline{68.7}          & \underline{60.3}          & \underline{51.9}         & 49.4         \\ 
HPRN~\cite{zhong2026hierarchical}    & \underline{87.8}          & \textbf{57.5}          & -          & 58.4          & -          & \textbf{51.6}          \\ \hline
\textbf{BLG}                                                               & \textbf{89.5} & \underline{56.2} & \textbf{69.4} & \textbf{60.8}        & \textbf{52.3} & \underline{49.7}          \\ \hline
\end{tabular}
}
\end{table}

\paragraph{Results Analysis on ERE-EN.}
Table~\ref{ere-en} presents results on the ERE-EN benchmark, which features more complex event schemas and diverse argument roles than ACE datasets. BLG achieves new state-of-the-art F1 scores of 89.5\%, 69.4\%, 60.8\%, and 52.3\% on entity recognition, trigger identification, trigger classification, and argument identification, respectively, consistently outperforming CRFIE across all subtasks and demonstrating robustness for complex event definitions. Across four benchmarks, BLG uniformly surpasses the high-order graph baseline CRFIE. Overall, the proposed BLG framework integrates fine-grained positional characteristics with coarse-grained global semantics, combining complementary structural and semantic cues to improve joint information extraction.

\begin{figure*}[t]
    \centering
    \begin{subfigure}[t]{0.24\textwidth}
        \centering
        \includegraphics[width=\linewidth]{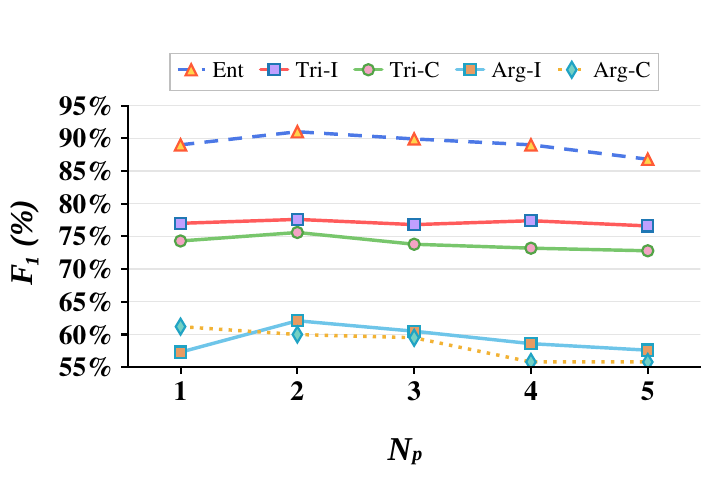}
        \caption{Position encoder layers.}
        \label{fig:parameter_layers}
    \end{subfigure}
    \hfill
    \begin{subfigure}[t]{0.24\textwidth}
        \centering
        \includegraphics[width=\linewidth]{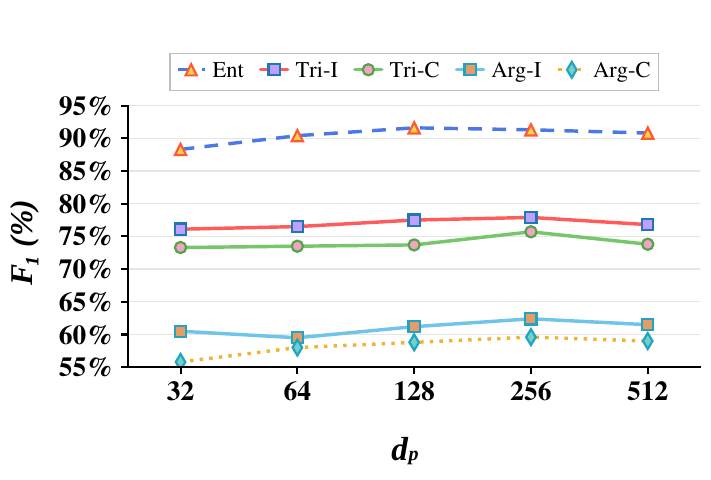}
        \caption{Hidden dimension.}
        \label{fig:parameter_hidden}
    \end{subfigure}
    \hfill
    \begin{subfigure}[t]{0.24\textwidth}
        \centering
        \includegraphics[width=\linewidth]{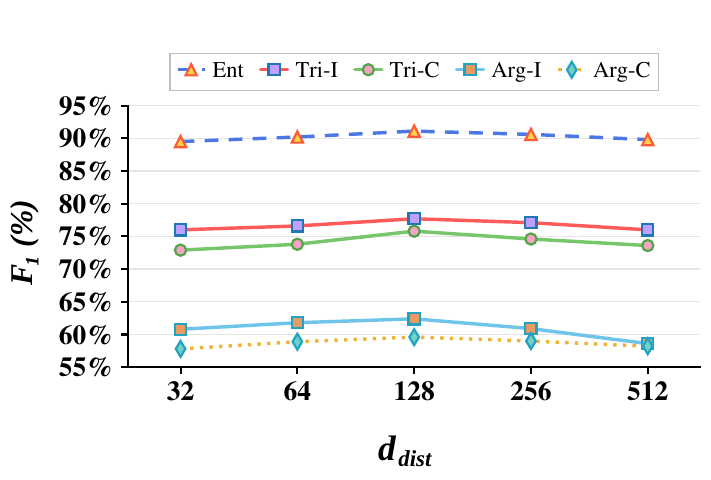}
        \caption{Distance encoding dimension.}
        \label{fig:parameter_distance}
    \end{subfigure}
    \hfill
    \begin{subfigure}[t]{0.24\textwidth}
        \centering
        \includegraphics[width=\linewidth]{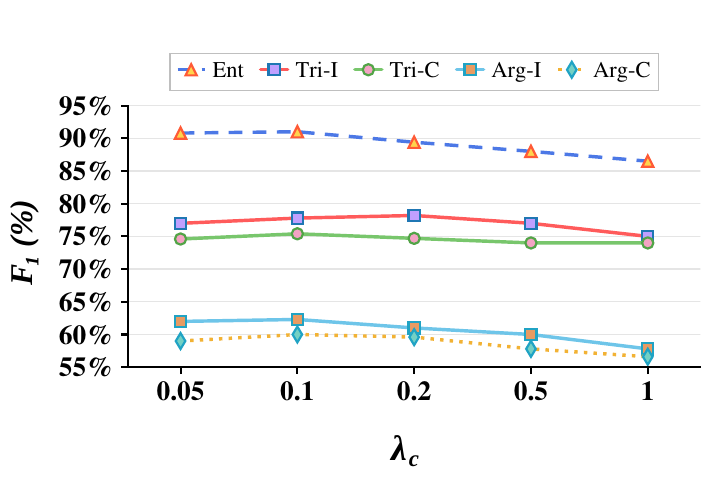}
        \caption{Context weight.}
        \label{fig:parameter_context}
    \end{subfigure}
    \caption{Parameter sensitivity analysis of BLG on ACE05-E. Each subfigure varies one hyperparameter while keeping the remaining settings fixed. The vertical axis reports F1 scores for entity, trigger, and argument extraction.}
    \label{fig:Parameter}
\end{figure*}

\begin{table}[t]
\caption{Ablation results on different modules in BLG.}
\label{ablation}
\centering
\resizebox{\columnwidth}{!}{
\begin{tabular}{lcccccc}
\hline
\multirow{2}{*}{Model} & \multicolumn{6}{c}{ACE05-E+}                                                                    \\ \cline{2-7}
                       & Ent           & Rel           & Tri-I         & Tri-C         & Arg-I         & Arg-C         \\ \hline
\textbf{BLG}                  & \textbf{92.1} & \textbf{68.1} & \textbf{77.8} & 75.7 & \textbf{62.5} & \textbf{60.1} \\
w/o Fine-grained             & 90.9          & 65.1          & 77.4          & 74.4          & 60.5          & 58.4          \\
w/o Coarse-grained               & 91.1          & 65.7          & 77.6          & \textbf{76.3}         & 61.7          & 58.9          \\
w/o MTL                  & 91.3          & 66.0          & 77.4          & 75.6          & 61.5          & 59.8          \\ \hline
\end{tabular}
}
\end{table}

\subsection{Ablation Studies}
Table~\ref{ablation} presents ablation results on ACE05-E+ to validate the efficacy of each module. Removing the fine-grained encoder causes consistent performance degradation across all subtasks, reducing the F1 scores of relation extraction, argument identification and argument classification by 3.0\%, 2.0\% and 1.7\%, respectively. This module delivers position-aware span representations and relation-adaptive distance scoring, which differentiates structurally similar instances and facilitates reliable dependency modeling on fully connected graphs. Eliminating the coarse-grained global encoder also impairs key extraction performance, with 2.4\% and 1.2\% F1 drops in relation extraction and argument classification. The prompt-enhanced global encoder supplements implicit semantic knowledge absent from local textual context, while the minor trigger classification improvement suggests negligible global semantic noise for limited trigger cases, verifying the necessity of global semantics for joint IE tasks.

Discarding multi-task gradient projection causes mild but steady performance drops, with relation extraction F1 falling from 68.1\% to 66.0\% and argument identification F1 decreasing from 62.5\% to 61.5\%, while trigger and argument classification remain largely unaffected. This mechanism mitigates gradient conflicts among heterogeneous extraction objectives and stabilizes training dynamics without serving as the primary performance driver. The three complementary modules jointly deliver optimal ACE05-E+ performance.

\subsection{Parameter Sensitivity Analysis}
Our hyperparameter sensitivity analysis over four benchmarks adopts ACE05-E results for illustration in Fig.~\ref{fig:Parameter}, with supplementary results of other datasets given in the appendix. BLG performs stably under moderate hyperparameter settings. Improperly sized position encoders cause performance degradation, whereas medium dimensions best capture fine-grained positional patterns. Similarly, inappropriate distance embedding sizes impair spatial modeling or introduce noise, supporting our adaptive distance decay design. Extreme context weights disturb local-global semantic balance, while moderate weights stabilize model performance and validate the effectiveness of density-adaptive fusion.

\subsection{Validating Distance-Aware Patterns}

We analyze token distance distribution of relational instances in joint IE to examine the spatial-semantic correlations overlooked by conventional fully connected graphs, which disregard text linearity through indiscriminate pairwise linking. We visualize ACE05-R statistics in Fig.~\ref{fig:analysis} and provide additional ERE-EN results in Appendix~\ref{sec:More Experimental Results}. The results exhibit a strong locality bias, with over 65\% of relations located within a four-token window, alongside category-specific distance preferences. GEN-AFF and PER-SOC relations appear predominantly within two tokens, whereas PHYS relations cover longer textual spans. These linguistic regularities motivate our adaptive distance decay design, which suppresses noisy long-range edges from uniform full-graph connections while preserving valid distant dependencies via relation-aware weighting. Consistent trends on ERE-EN further verify the generalizability of distance-sensitive graph modeling for joint information extraction.

\begin{figure}[t]
    \centering
    \includegraphics[width=0.95\linewidth]{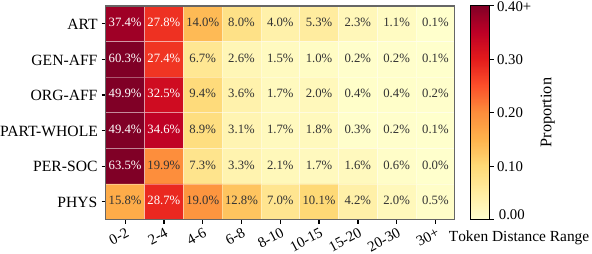}
    \caption{Distance distribution of relation types on ACE05-R. Darker colors indicate higher proportions.}
    \vspace{-0.2cm}
    \label{fig:analysis}
\end{figure}

\section{Conclusion}\label{Conclusion}
This paper proposes BLG, a dual-scale graph encoding framework for addressing dependency modeling limitations in joint IE. At the fine-grained level, BLG combines Neural ODE-based position encoding with adaptive distance modeling to enhance the directionality and spatial awareness of fully connected graph representations. At the coarse-grained level, an LLM-based global prompt library and a density-adaptive fusion mechanism are introduced to adjust the contribution of global semantic information according to instance sparsity. Consistent SOTA gains over high-order graph baselines across four benchmarks validate the benefits of merging local positional cues and global LLM semantics. For future work, we will combine this dual-scale architecture with lightweight LLM fine-tuning to strengthen zero/few-shot generalization without excessive parameter overhead.

\section*{Acknowledgments}
This work was supported in part by the National Natural Science Foundation of China under Grant No.~62602280 and No.~62372242, the Fundamental Research Funds for the Key Laboratory of Symbolic Computation and Knowledge Engineering of the Ministry of Education, Jilin University, under Grant No.~93K172025K22, and the General Project for Basic Scientific Research of Higher Education Institutions in Jiangsu Province, under Grant No.~25KJB520028.

\bibliography{aaai2027}

% ===================================================================
% Appendix
% ===================================================================
\newpage

\appendix

\section{Algorithm Design}
\label{sec:Algorithm}

The complete process is detailed in Algorithm~\ref{alg:blg}.
Lines 1--5 encode the candidate nodes and compute the
distance-aware edge scores. Lines 6--12 perform coarse-grained
global encoding and density-adaptive fusion (DAF). Lines
13--16 compute the high-order factor scores, conduct joint
inference, and return the final predictions.

\begin{algorithm}[htbp]
\caption{BLG: Dual-Scale Graph Encoding for Joint IE}
\label{alg:blg}
\begin{algorithmic}[1]

\REQUIRE Sentence $w$, candidate entity node set
$\mathcal{V}_{\mathrm{ent}}$, candidate trigger node set
$\mathcal{V}_{\mathrm{tri}}$, and prompt library $P$

\ENSURE Labels
$Y=\{\text{entities, events, relations, arguments}\}$

\STATE $H \leftarrow \text{BERT}(w)$

\FOR{each node
$n \in \mathcal{V}_{\mathrm{ent}}
\cup \mathcal{V}_{\mathrm{tri}}$}

    \STATE $z_n^{\mathrm{local}}
    \leftarrow
    \text{AvgPool}(H[n])+\text{ODE}(n)$

\ENDFOR

\STATE $S^{\mathrm{edge}}
\leftarrow
\text{DistanceAwareBiaffine}(Z^{\mathrm{local}})$

\STATE \COMMENT{Coarse-grained global encoding}

\STATE $H_{\mathrm{global}}
\leftarrow
\text{BERT}([w;\text{Retrieve}(w,P)])$;
$g_{\mathrm{doc}}
\leftarrow
\text{AttnPool}(H_{\mathrm{global}})$

\FOR{each node
$n \in \mathcal{V}_{\mathrm{ent}}
\cup \mathcal{V}_{\mathrm{tri}}$}

    \STATE $z_n^{\mathrm{global}}
    \leftarrow
    \text{MultiHeadAttn}
    (z_n^{\mathrm{local}},
    H_{\mathrm{global}},
    H_{\mathrm{global}})$

\ENDFOR

\STATE $\rho
\leftarrow
1-\dfrac{
|\mathcal{V}_{\mathrm{ent}}
\cup \mathcal{V}_{\mathrm{tri}}|
}{|w|}$;
$w_g
\leftarrow
\sigma(\text{FFN}_{\mathrm{sparsity}}(\rho))$

\STATE $Z^{\mathrm{fused}}
\leftarrow
\text{DAF}
(Z^{\mathrm{local}},
Z^{\mathrm{global}},
g_{\mathrm{doc}},
w_g)$

\STATE $(S^{\mathrm{node}},
S^{\mathrm{bin}},
S^{\mathrm{ter}})
\leftarrow
\text{FactorScoring}
(Z^{\mathrm{local}},Z^{\mathrm{fused}})$

\STATE $Q
\leftarrow
\text{MFVI}
(S^{\mathrm{node}},
S^{\mathrm{edge}},
S^{\mathrm{bin}},
S^{\mathrm{ter}})$

\STATE $Y \leftarrow \arg\max Q$

\RETURN $Y$

\end{algorithmic}
\end{algorithm}

\section{Detailed Joint Decoding Procedure}
\label{sec:appendix_inference}

The main text presents the binary and ternary factor scores, the corresponding high-order messages, and the posterior update for edge variables. For completeness, this section provides the detailed factor notation, MFVI initialization, node-variable updates, and the complete joint decoding procedure. All unary and high-order factor potentials are computed from the proposed dual-scale fused representations, while the edge posteriors are initialized using the relation-specific distance-aware scores.

\paragraph{Factor Notation.}
For a binary factor involving two edges $(i,j)$ and $(i,k)$ that share node $i$, let $r_m\in\mathcal{R}_{ij}$ and $r_n\in\mathcal{R}_{ik}$ denote their candidate edge labels. The corresponding label embeddings are denoted by $\mathbf{h}_{m}^{1}$ and $\mathbf{h}_{n}^{2}$. The projected node representations and edge-label embeddings in Eq.~\eqref{eq:binary_score} share the same latent dimension $d_3$. Since exchanging the two adjacent edges does not change the dependency induced by their shared node, the binary factor is symmetric:
\begin{align}
    s_{ijkmn}^{\mathrm{bin}}
    =
    s_{ikjnm}^{\mathrm{bin}}.
    \label{eq:binary_symmetry}
\end{align}

For a ternary factor involving an edge $(i,j)$ and its two endpoint nodes, let $l_p\in\mathcal{L}_{i}$ and $l_q\in\mathcal{L}_{j}$ denote the candidate labels of nodes $i$ and $j$, respectively, and let $r_m\in\mathcal{R}_{ij}$ denote the candidate edge label. Their label embeddings are represented by $\mathbf{e}_{p}^{\mathrm{head}}$, $\mathbf{e}_{q}^{\mathrm{tail}}$, and $\mathbf{h}_{m}^{\mathrm{edge}}$. All representations in Eq.~\eqref{eq:ternary_score} are projected into the same latent factor space of dimension $d_4$.

\paragraph{MFVI Initialization.}
Before iterative message passing, the posterior distributions of node and edge variables are initialized using their unary scores. For node variable $X_i$ and edge variable $X_{ij}$, we define:
\begin{align}
\begin{split}
    Q_i^{(0)}(l_p)
    &=
    \operatorname{softmax}_{l_p}
    \left(
    s_{i,p}^{\,n}
    \right),\\
    Q_{ij}^{(0)}(r_m)
    &=
    \operatorname{softmax}_{r_m}
    \left(
    s_{ij,m}^{\,e}
    \right).
\end{split}
\label{eq:mfvi_initialization}
\end{align}
Here, $s_{i,p}^{\,n}$ is the unary score of assigning label $l_p$ to node $i$, and $s_{ij,m}^{\,e}$ is the distance-aware score of assigning label $r_m$ to edge $(i,j)$.

\paragraph{Node-Variable Messages.}
The main text defines the binary and ternary messages received by an edge variable. A node variable is updated using messages from the ternary factors associated with its incident edges. Let $\mathcal{N}_{i}^{\mathrm{out}}$ and $\mathcal{N}_{i}^{\mathrm{in}}$ denote the nodes connected to $i$ through outgoing and incoming candidate edges, respectively. When node $i$ serves as the head endpoint of an edge, its ternary message is:
\begin{align}
    F_{\mathrm{head}}^{(t)}
    (X_i=l_p)
    = \\
    \sum_{j\in\mathcal{N}_{i}^{\mathrm{out}}}
    \sum_{l_q\in\mathcal{L}_{j}}
    \sum_{r_m\in\mathcal{R}_{ij}}
    s_{ijpqm}^{\mathrm{ter}}
    Q_j^{(t)}(l_q)
    Q_{ij}^{(t)}(r_m).
    \label{eq:head_node_message}
\end{align}

When node $i$ serves as the tail endpoint of an edge, the corresponding message is:
\begin{align}
    F_{\mathrm{tail}}^{(t)}
    (X_i=l_p)
    = \\
    \sum_{j\in\mathcal{N}_{i}^{\mathrm{in}}}
    \sum_{l_q\in\mathcal{L}_{j}}
    \sum_{r_m\in\mathcal{R}_{ji}}
    s_{jiqpm}^{\mathrm{ter}}
    Q_j^{(t)}(l_q)
    Q_{ji}^{(t)}(r_m).
    \label{eq:tail_node_message}
\end{align}

The complete message received by node $i$ is the sum of the two directional components:
\begin{align}
    F_{\mathrm{node}}^{(t)}
    (X_i=l_p)
    =
    F_{\mathrm{head}}^{(t)}
    (X_i=l_p)
    +
    F_{\mathrm{tail}}^{(t)}
    (X_i=l_p).
    \label{eq:complete_node_message}
\end{align}

The posterior distribution of node $i$ is then updated as:
\begin{align}
    Q_i^{(t+1)}(l_p)
    =
    \operatorname{softmax}_{l_p}
    \left(
    s_{i,p}^{\,n}
    +
    \beta_3
    F_{\mathrm{node}}^{(t)}
    (X_i=l_p)
    \right),
    \label{eq:node_posterior}
\end{align}
where $\beta_3$ controls the contribution of high-order messages to the node posterior.

\paragraph{Complete Joint Decoding.}
At each MFVI iteration, the binary and ternary edge messages are first computed according to Eq.~\eqref{eq:factor_messages}, after which the edge posteriors are updated using Eq.~\eqref{eq:edge_posterior}. The node messages in Eqs.~\eqref{eq:head_node_message}--\eqref{eq:complete_node_message} are then aggregated, and the node posteriors are updated using Eq.~\eqref{eq:node_posterior}. The implementation adopts asynchronous message passing, where each update uses the latest available posterior distributions. For notational clarity, the equations above use the iteration index $t$ uniformly.

After $T$ MFVI iterations, the final node and edge labels are obtained by maximum posterior decoding:
\begin{align}
\begin{split}
    \hat{l}_{i}
    &=
    \arg\max_{l_p\in\mathcal{L}_{i}}
    Q_i^{(T)}(l_p),\\
    \hat{r}_{ij}
    &=
    \arg\max_{r_m\in\mathcal{R}_{ij}}
    Q_{ij}^{(T)}(r_m).
\end{split}
\label{eq:final_decoding}
\end{align}
The predicted node labels correspond to entity or event types, whereas the predicted edge labels correspond to relation types or event-argument roles. In our experiments, the number of MFVI iterations is set to $T=5$.

\paragraph{Integration with Dual-Scale Representations.}
The binary and ternary factor potentials are computed from the dual-scale fused node representations $\mathbf{z}_{i}^{\mathrm{fused}}$, and the initial edge posteriors are determined by the relation-specific distance-aware scores in Eq.~\eqref{eq:distance_aware_score}. Consequently, the continuous positional information, relation-specific distance preferences, and global semantic evidence introduced by BLG are propagated through the high-order graphical structure during each MFVI iteration. This allows node and edge predictions to be refined jointly rather than decoded independently.

\section{Datasets}
\label{sec:appendix_datasets}
We evaluate BLG on four widely used information extraction benchmarks: ACE05-R, ACE05-E, ACE05-E+, and ERE-EN. Following prior joint IE studies~\cite{wadden2019entity,CRFIE}, we use the standard training, development, and test splits for all datasets.

\begin{itemize}
    \item \textbf{ACE05-R:}
    ACE05-R is a relation-centric benchmark derived from the English portion of the ACE 2005 corpus\footnote{\url{https://catalog.ldc.upenn.edu/LDC2006T06}}. It evaluates entity recognition and relation extraction, covering 7 entity types and 6 relation types. The corpus contains documents from multiple genres, including newswire, broadcast conversations, and web data.

    \item \textbf{ACE05-E:}
    ACE05-E is an event-centric configuration derived from the same ACE 2005 corpus. It evaluates entity recognition, event-trigger identification and classification, and event-argument identification and classification. The dataset contains 7 entity types, 33 event types, and 22 argument roles.

    \item \textbf{ACE05-E+:}
    ACE05-E+ is the expanded joint IE configuration of ACE05 used in prior work. In addition to entities, event triggers, and arguments, it includes relation extraction within the same evaluation setting. It therefore covers 7 entity types, 6 relation types, 33 event types, and 22 argument roles, providing a more comprehensive benchmark for evaluating cross-task and cross-instance interactions.

    \item \textbf{ERE-EN:}
    ERE-EN combines three English datasets from the Deep Exploration and Filtering of Text program: LDC2015E29\footnote{\url{https://catalog.ldc.upenn.edu/LDC2015E29}}, LDC2015E68\footnote{\url{https://catalog.ldc.upenn.edu/LDC2015E68}}, and LDC2015E78\footnote{\url{https://catalog.ldc.upenn.edu/LDC2015E78}}. It contains 7 entity types, 5 relation types, 38 event types, and 20 argument roles. Compared with the ACE benchmarks, ERE-EN contains a larger event schema and more diverse event--argument structures, making it a challenging benchmark for joint entity, relation, and event extraction.
\end{itemize}

\paragraph{Evaluation metrics.}
Following established dataset-specific evaluation protocols in prior joint IE studies~\cite{ONEIE,wang2021unire,CRFIE}, we report the conventional metric set associated with each benchmark. ACE05-E focuses on entity and event extraction, ACE05-E+ and ERE-EN additionally evaluate relation extraction, while ACE05-R adopts a relation-centric setting that includes the stricter Rel+ metric. Therefore, differences in the reported metrics reflect the standard task configuration of each benchmark rather than selective reporting.
Specifically, Ent, Rel, Tri-I, Tri-C, Arg-I, and Arg-C denote entity recognition, relation extraction, event-trigger identification, event-trigger classification, event-argument identification, and event-argument classification, respectively. Rel+ denotes the stricter relation extraction metric used for ACE05-R. F1 is used as the primary evaluation measure for all metrics.

\section{Baseline Details}
\label{sec:appendix_baselines}

For a comprehensive performance comparison, we compare BLG with representative generative, autoregressive, and classification-based information extraction models. These baselines cover span-based modeling, global decoding, graph interaction, high-order inference, semantic graph encoding, and progressive reasoning.

\paragraph{Generative and Autoregressive Models.}
\begin{itemize}
    \item \textbf{Text2Event~\cite{lu2021text2event}:}
    Text2Event formulates event extraction as a controllable sequence-to-structure generation task. It uses a predefined event schema to guide the generation of event triggers, event types, and argument structures.

    \item \textbf{UIE~\cite{lu2022unified}:}
    UIE introduces a unified structure generation framework for heterogeneous information extraction tasks. It represents different extraction schemas through a structural extraction language and generates structured outputs under schema-based guidance.

    \item \textbf{ATG~\cite{zaratiana2024autoregressive}:}
    ATG formulates joint entity and relation extraction as an autoregressive text-to-graph generation problem. It sequentially generates graph nodes and edges to construct the final entity--relation structure.
\end{itemize}

\paragraph{Classification-Based Models.}
\begin{itemize}
    \item \textbf{DYGIE++~\cite{wadden2019entity}:}
    DYGIE++ uses contextualized span representations and dynamic span-graph propagation to jointly model entities, relations, and events. Information is iteratively propagated among candidate spans to refine their representations.

    \item \textbf{OneIE~\cite{ONEIE}:}
    OneIE employs a shared encoder and task-specific classifiers for entity, relation, and event extraction. It incorporates global features and graph-based decoding to capture dependencies among different information types.

    \item \textbf{PURE~\cite{zhong2020frustratingly}:}
    PURE adopts a pipeline framework with independently trained entity and relation models. It demonstrates that strong pretrained encoders and carefully designed span representations can achieve competitive entity and relation extraction performance.

    \item \textbf{UniRE~\cite{wang2021unire}:}
    UniRE maps entity and relation predictions into a unified label space, allowing entity recognition and relation extraction to be handled within a unified table-filling framework.

    \item \textbf{GraphIE~\cite{van2022joint}:}
    GraphIE models inter-instance and inter-label dependencies through data-driven dependency graphs. Graph-based message propagation is used to enhance representations for entities, relations, and events.

    \item \textbf{AMRIE~\cite{zhang2021abstract}:}
    AMRIE incorporates Abstract Meaning Representation graphs into joint information extraction. The semantic graph provides structured prior information for enhancing instance encoding and joint decoding.

    \item \textbf{CRFIE~\cite{CRFIE}:}
    CRFIE formulates joint information extraction as a neural high-order conditional random field. Binary and ternary factors are introduced to model cross-instance and cross-task dependencies, followed by approximate joint inference.

    \item \textbf{Recollect~\cite{recollect}:}
    Recollect introduces a recollect-tuning strategy for joint entity and relation extraction, aiming to strengthen the reuse of task-relevant information during representation learning and prediction.

    \item \textbf{HPRN~\cite{zhong2026hierarchical}:}
    HPRN introduces a hierarchical progressive reasoning framework that progressively integrates instance representations and label information through a three-stage reasoning process, thereby refining cross-task interactions for joint information extraction.
\end{itemize}

\section{Implementation Details}
\label{sec:appendix_implementation}

To ensure efficient batching, shorter sequences were padded with [PAD] tokens to match the maximum length within each batch, and corresponding attention masks were generated to mask the padded positions.

The Neural ODE module employed a two-layer fully connected network as the dynamics function, with a hidden dimension of 256, a GELU activation function, and a dropout rate of 0.1. The ODE solver utilized the \texttt{dopri5} adaptive-step Runge--Kutta method, with both relative and absolute tolerances set to $1\times10^{-5}$. The position encoding scale parameter was initialized to 0.01 and dynamically adjusted through learnable parameters. To improve computational efficiency, we implemented a position encoding cache mechanism with a capacity of 1000.

For the distance decay mechanism, the distance encoding dimension was set to 128, using sine/cosine encoding to capture distance patterns at different granularities. Distance normalization employed the maximum sequence length as the denominator, with the scaling factor $\gamma$ set to 10000. Each relation type and role type learned independent distance preference patterns through dedicated FFNs that mapped type embeddings to distance weight matrices.

The global information prompt library was pre-constructed using a large language model and contained five semantically equivalent variants for each training sample. The multi-head attention mechanism utilized 8 attention heads with a dropout rate of 0.1 in batch-first mode. Document-level representations were obtained through attention-weighted pooling, with the weights computed via a single-layer linear transformation.

In the density-adaptive fusion strategy, instance sparsity was calculated as $1-$ (number of entities $+$ number of triggers) / sequence length, consistent with Eq.~\eqref{eq:instance_sparsity}. The sparsity-to-weight transformation network consisted of two fully connected layers with dimensions $1 \rightarrow 16 \rightarrow 1$, using a ReLU activation function and a sigmoid output. Local and global representations were fused through a gating mechanism, with the gating weights computed via independent linear transformations. The initial global weight and context weight parameters were both initialized to 0.1.

After the identification module was pretrained to convergence, its parameters were frozen during the subsequent training stage. The remaining trainable components were optimized using the AdamW optimizer with an initial learning rate of $1\times10^{-4}$, $\beta_1=0.9$, $\beta_2=0.999$, and a weight decay coefficient of 0.01. The learning rate schedule employed linear warmup for 10\% of the total training steps, followed by linear decay to 0. The batch size was set to 32, and the number of mean-field variational inference iterations was set to 5 using an asynchronous message-passing strategy.

\section{More Experimental Results}
\label{sec:More Experimental Results}

\paragraph{Results Analysis on ACE05-E.} ACE05-E and ACE05-E+ are derived from the same ACE 2005 corpus and share substantially overlapping entity and event annotations. Since ACE05-E+ additionally evaluates relation extraction and therefore covers a more complete joint IE setting, we retain it as the representative ACE benchmark in the main text. Table~\ref{tab:ace05-e-appendix} reports the supplementary results on ACE05-E, an event-centric setting derived from the ACE 2005 corpus. Because ACE05-E substantially overlaps with ACE05-E+ in its entity and event annotations, we place these results in the appendix to reduce repetitive presentation in the main text while preserving the complete experimental comparison.

BLG achieves F1 scores of 91.8\%, 78.1\%, 75.2\%, 60.4\%, and 59.8\% on Ent, Tri-I, Tri-C, Arg-I, and Arg-C, respectively. Compared with CRFIE, BLG improves these metrics by 1.2, 0.4, 1.4, 0.8, and 2.3 percentage points, respectively. BLG achieves the best entity-recognition result and the second-best results on all four event-extraction metrics. The improvements are particularly clear on Tri-C and Arg-C, supporting the effectiveness of the proposed dual-scale encoding for distinguishing event types and argument roles. These supplementary results are consistent with the overall performance trends observed on ACE05-E+.

\begin{figure*}[t]
    \centering
    \includegraphics[width=0.95\linewidth]{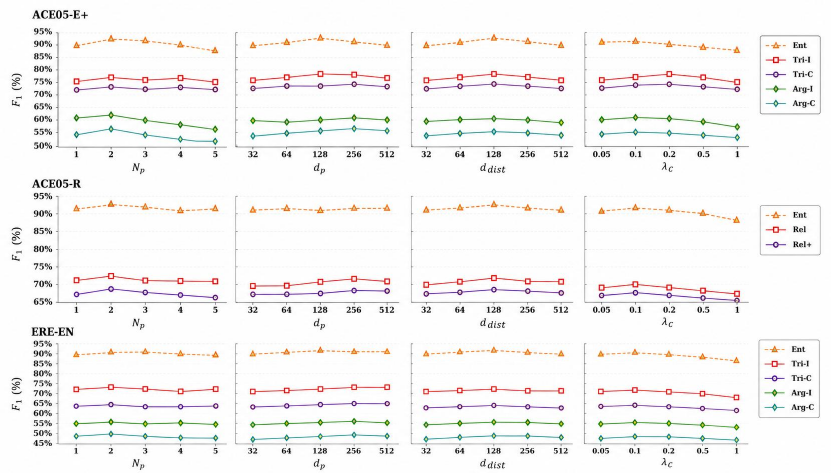}
    \caption{Additional parameter sensitivity results of BLG on ACE05-E+, ACE05-R, and ERE-EN. The three rows correspond to the three datasets, respectively, while the four columns vary the number of position encoder layers ($N_p$), the hidden dimension of the position encoder ($d_p$), the distance encoding dimension ($d_{\mathrm{dist}}$), and the context weight ($\lambda_c$). The vertical axis reports F1 scores for the evaluation metrics used by each dataset, with the remaining hyperparameters kept fixed.}
    \label{fig:app_parameter}
\end{figure*}

\begin{table}[t]
\centering
\small
\setlength{\tabcolsep}{3.0pt}
\renewcommand{\arraystretch}{1.05}
\caption{Supplementary results on ACE05-E. UIE results are obtained using T5-large; PURE and UniRE results are obtained using ALBERT-XXLarge-v1; all other results are obtained using the BERT-large pretrained model.}
\label{tab:ace05-e-appendix}

\resizebox{\columnwidth}{!}{%
\begin{tabular}{@{}lccccc@{}}
\hline
Models & Ent & Tri-I & Tri-C & Arg-I & Arg-C \\
\hline
DYGIE++~\cite{wadden2019entity}
& 89.7 & 76.5 & 69.7 & 53.0 & 48.8 \\

OneIE~\cite{ONEIE}
& 90.2 & 78.0 & 74.7 & 59.2 & 56.8 \\

PURE~\cite{zhong2020frustratingly}
& -- & -- & 71.9 & -- & 53.8 \\

UniRE~\cite{wang2021unire}
& 90.2 & 77.4 & 74.2 & 58.6 & 57.5 \\

GraphIE~\cite{van2022joint}
& 90.6 & \textbf{78.5} & \textbf{75.7}
& 60.1 & 58.8 \\

UIE~\cite{lu2022unified}
& 86.3 & -- & 73.4 & -- & 54.8 \\

CRFIE~\cite{CRFIE}
& 90.6 & 77.7 & 73.8 & 59.6 & 57.5 \\

DAT-GAT~\cite{cheng2025joint}
& -- & 74.0 & 74.2 & \textbf{67.0} & 58.3 \\

HPRN~\cite{zhong2026hierarchical}
& \underline{91.7} & -- & \textbf{75.7}
& -- & \textbf{60.3} \\
\hline
\textbf{BLG}
& \textbf{91.8}
& \underline{78.1}
& \underline{75.2}
& \underline{60.4}
& \underline{59.8} \\
\hline
\end{tabular}%
}
\end{table}

\paragraph{Parameter Sensitivity Analysis.}
In the main text, we report the parameter sensitivity results on ACE05-E as the representative case. To further examine the robustness of BLG across different benchmarks, we provide additional parameter sensitivity results on the remaining datasets in Fig.~\ref{fig:app_parameter}. These results complement Fig.~\ref{fig:Parameter} and cover ACE05-E+, ACE05-R, and ERE-EN.

Overall, the additional results show trends consistent with those observed on ACE05-E. The number of position encoder layers and the hidden dimension generally achieve better performance under moderate settings, while overly shallow or overly large configurations may reduce extraction accuracy. This indicates that the Neural ODE-based position encoder requires sufficient capacity to model continuous positional dynamics, but excessive complexity may introduce optimization difficulty or overfitting.

The distance encoding dimension also affects model performance across datasets. A small distance encoding dimension may be insufficient to represent fine-grained spatial dependency patterns, whereas an overly large dimension may introduce redundant distance features. The context weight controls the balance between local structural evidence and global semantic priors. Extreme values may cause the model to over-rely on either local graph information or global semantic information, while moderate values help maintain more effective local-global complementarity. These results suggest that BLG remains relatively stable across datasets under reasonable hyperparameter settings.

\begin{figure}[t]
    \centering
    \includegraphics[width=0.95\linewidth]{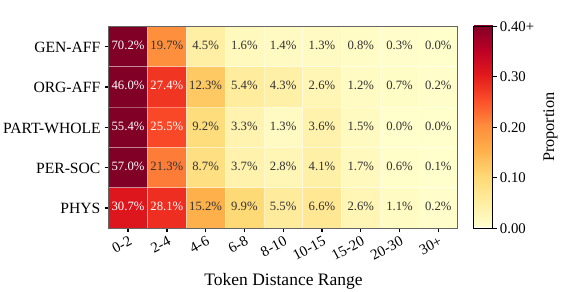}
    \caption{Distance distribution of relation types on ERE-EN. Rows denote relation types, columns denote token-distance ranges between entity pairs, and each cell reports the proportion of relation instances within the corresponding distance range. Darker colors indicate higher proportions.}
    \label{fig:app_distance_ereen}
\end{figure}

\paragraph{Validating Distance-Aware Patterns.}
In the main text, we use ACE05-R to illustrate the distance distribution of relation types. To verify whether similar distance-aware patterns also hold in a more complex benchmark, we further analyze the relation-type distance distribution on ERE-EN. The result is shown in Fig.~\ref{fig:app_distance_ereen}.

As shown in Fig.~\ref{fig:app_distance_ereen}, relation instances in ERE-EN also exhibit clear locality preferences. Most relation instances are concentrated in short-distance ranges, indicating that many entity relations are expressed through local textual structures. Meanwhile, some relation types still maintain non-negligible proportions at medium-distance ranges, suggesting that a purely local graph structure may miss valid dependencies.

These observations are consistent with the ACE05-R analysis in the main text. On the one hand, the strong locality preference supports the need to suppress noisy long-range interactions in fully connected graphs. On the other hand, the existence of medium-distance dependencies indicates that simply pruning all long-distance edges is not desirable. Therefore, relation-specific distance modeling provides a more flexible solution: it can down-weight spurious connections while preserving useful dependency patterns according to relation type. This further supports the design of the adaptive distance decay mechanism in BLG.

\end{document}